\documentclass[11pt]{article}

\usepackage[margin=1in]{geometry}
\usepackage[T1]{fontenc}
\usepackage{amsmath,amssymb}
\usepackage{booktabs}
\usepackage{float}
\usepackage{graphicx}
\usepackage{xcolor}
\usepackage{microtype}
\usepackage[numbers,sort&compress]{natbib}
\usepackage[colorlinks=true,allcolors=blue!60!black]{hyperref}

\DeclareMathOperator*{\argmax}{arg\,max}
\newcommand{\vecop}{\operatorname{vec}}
\newcommand{\zb}{z_{\mathrm{brain}}}
\newcommand{\zi}{z_{\mathrm{image}}}
\newcommand{\LN}{\operatorname{LayerNorm}}
\usepackage{authblk} 

\title{Mid-level visual statistics, not semantic embeddings,\\
       are the right target for EEG image retrieval}
\author[1]{Jaime Delgado Saa}
\author[1]{Graeme Moffat}
\author[1]{Trent McConaghy}
\affil[1]{Xtropi PTE. LTD.}
\date{}

\begin{document}
\maketitle

\begin{abstract}
Decoding which image a person is viewing from their EEG is normally posed as
aligning the neural response to the embedding of a pretrained vision model, almost
always a semantic one such as CLIP. The encoder architecture has received
considerable attention; the choice of alignment target, which determines what the
encoder is asked to predict, has received much less. We compare ten image
representations under a single pipeline in which the brain encoder, the data, the
split, the objective and the evaluation are held fixed and only the representation
varies. Across two datasets and thirty participants, recorded in different
laboratories and with different equipment, representations of mid-level visual structure outperform semantic
embeddings by a wide margin. The same pattern holds within one network, where
only depth changes: successive stages of an ImageNet-trained ResNet50 improve up
to the third and then collapse at the fourth and most semantic stage, which falls
below every earlier stage and below CLIP. We also replace the usual contrastive
objective with one adapted to repeated trials, treating the repeats of an image as
simultaneous positives of a single response, and train on single trials rather
than on their average. A representation
combining oriented energy, texture statistics and local appearance measurements
reaches 87.5\,\% Top-1 in 200-way zero-shot identification on THINGS-EEG2 and
13.8\,\% on Alljoined-1.6M, in both cases
above the best published results, against 35.2\,\% for CLIP ViT-bigG/14 measured
through the same pipeline. Our results show that a representation combining mid-level
visual features, rather than one built around semantics, together with a loss
function fitted to the structure of the task, produces a substantial improvement
in the ability to retrieve images from EEG.
\end{abstract}

\section{Introduction}

Interest in brain--computer interfaces has grown rapidly as the hardware needed to
record neural activity has become cheaper and more portable, and as machine
learning methods have become capable of extracting structure from noisy,
high-dimensional recordings. Decoding what a person is seeing is a central problem
in the field, as image-based communication has the potential to increase the
bandwidth of a brain--computer interface. It is also a well-posed task with an
unambiguous ground truth, and progress on it bears directly on restorative,
assistive, entertainment and productivity applications.

The modern form of the problem was established with functional magnetic resonance
imaging. \citet{kay2008identifying} showed that a natural image a participant was
viewing could be identified from the fMRI response among a large set of
candidates, establishing identification from brain activity as a tractable task.
The arrival of large generative models made reconstruction, rather than
identification, feasible: \citet{takagi2023high} and \citet{ozcelik2023natural}
conditioned latent diffusion models on fMRI-derived features, and
\citet{scotti2023mindeye} combined contrastive alignment with a diffusion prior to
reconstruct images from the response of individual participants. These results
share a common structure, in which brain activity is mapped into the embedding
space of a pretrained vision model and that embedding drives a generator.

fMRI, however, is immobile, expensive and slow, which limits its use outside the
laboratory. Electroencephalography has consequently gained traction: it is
portable, inexpensive and has millisecond temporal resolution, at the cost of a
far lower signal-to-noise ratio and no direct spatial localisation. The release of
large, densely sampled EEG datasets of visual responses has made the comparison
with fMRI work possible. 

Work on EEG has largely inherited the structure established on fMRI. Methods
differ in the brain encoder, in whether a model is trained per participant or
shared across them, and in the generator, but they agree in aligning EEG to the
embedding of a pretrained vision model, most often CLIP \citep{radford2021clip}.
ATM-S \citep{li2024atms} aligns EEG to CLIP and drives a guided diffusion
pipeline; ENIGMA \citep{kneeland2026enigma} aligns to CLIP ViT-H/14 with a
subject-unified backbone and a small number of per-subject alignment layers,
reaching, at the time of its publication, state-of-the-art reconstruction quality 
on both THINGS-EEG2 and Alljoined-1.6M with a fraction of the parameters of earlier work.

The choice of alignment target has received far less attention than the encoder
architecture, although it determines what the encoder is being asked to predict.
That the target matters is already visible in the literature.
\citet{zheng2026hve} improve retrieval substantially by fusing two CLIP
encoders with the latent of a variational autoencoder, which carries appearance rather than
semantics, and \citet{wang2026nvol} report that a fusion of three intermediate
CLIP layers is a better target than the final semantic layer. Both
observations point in the same direction without stating it directly: the features
of a pretrained network that EEG predicts best are not its most semantic ones.

This paper makes that the object of study. We compare ten image representations
under a single pipeline, holding the brain encoder, the data, the split, the
objective and the evaluation fixed so that only the representation varies. Across
two datasets and thirty participants, recorded in different laboratories and with
different equipment, the ordering is consistent: representations of mid-level
visual structure (oriented energy, texture, colour, coarse layout and scene
statistics, computed locally) outperform semantic embeddings by a wide margin. This is not only a difference between
unrelated models. Within one network, where the architecture, the training data
and the extraction recipe are fixed and only depth changes, the same pattern
holds: successive stages of an ImageNet-trained ResNet50 improve monotonically up
to the third, then collapse at the fourth and most semantic stage, which falls
below every earlier stage and below CLIP. A
representation built from mid-level image statistics proposed here reaches 87.5\,\% Top-1 in
200-way zero-shot identification on THINGS-EEG2, against 35.2\,\% for CLIP
ViT-bigG/14 measured through the same pipeline.

We also depart from the usual training objective. Most EEG decoding methods
average the repeats of an image before training, which gives one vector per image
and makes the standard single-positive contrastive loss, InfoNCE
\citep{oord2018cpc}, directly applicable. We
instead train on single trials, because single trials are the regime in which a
deployed system would have to operate. That choice
requires an objective that can accept several trials of the same image at once,
and we use one that treats them as simultaneous positives of that image
(Section~\ref{sec:loss}).

Our contributions are: (i) a controlled comparison of ten image representations
for EEG retrieval, on two datasets and two recording systems, showing that
mid-level visual features are a better target than semantic embeddings; (ii) a
contrastive objective adapted to repeated trials;  and (iii) state-of-the-art 200-way
zero-shot retrieval on THINGS-EEG2 and Alljoined-1.6M.

\section{Method}

\subsection{Datasets}
\label{sec:datasets}
In this work we use two datasets, THINGS-EEG2 \cite{gifford2022things} and Alljoined-1.6M \cite{alljoined2025}. 
Both make use of stimuli from the THINGS database \cite{hebart2019things} under a rapid serial visual 
presentation (RSVP) paradigm. The datasets match not only images but also timing and train/test splits. 
The difference is in the number of subjects and the type of amplifier used for recording the brain activity. 
Alljoined-1.6M uses a consumer-grade EEG amplifier, THINGS-EEG2 a research-grade one.

\paragraph{THINGS-EEG2 \cite{gifford2022things}.}
\begin{itemize}
  \item 10 participants, each recorded over four sessions. EEG from a
        64-channel EASYCAP arranged in the 10--10 system with a BrainVision
        actiCHamp amplifier, acquired at 1000\,Hz, online filtered
        0.1--100\,Hz and referenced to Fz. We resample to 250\,Hz.
  \item RSVP: rapid sequences of 20 images. Each sequence opened with 750\,ms of
        blank screen, then each image was presented centrally for 100\,ms at a
        stimulus onset asynchrony of 200\,ms, and closed with a further 750\,ms
        of blank screen.
  \item Orthogonal task: after each sequence participants had up to 2\,s to blink
        and then report by keypress whether a target image had appeared. 
        Targets occurred in 6 sequences per run. A central bull's-eye fixation target 
        was present throughout. The task is orthogonal to stimulus identity, 
        so it does not confound the decoding.
  \item Stimuli: the 1,854 THINGS concepts were split pseudo-randomly into 1,654
        training and 200 test concepts with no overlap, under the constraint that
        the 27 higher-level categories keep the same proportion in both
        partitions.
  \item Training partition: $1{,}654 \times 10 = 16{,}540$ image conditions, each
        presented 4 times. Test partition: $200 \times 1 = 200$ image conditions,
        each presented 80 times. 82,160 trials per participant.
\end{itemize}

\paragraph{Alljoined-1.6M \cite{alljoined2025}.}
\begin{itemize}
  \item 20 participants, four sessions each on separate days of roughly two
        hours. EEG from an Emotiv Flex 2, a 32-channel wireless system with
        gel-based sintered Ag/AgCl electrodes, acquired at 256\,Hz and
        resampled to 250\,Hz.
  \item Presentation in PsychoPy on a grey background at about 60\,cm, subtending
        $7^\circ$, with a small fixation dot throughout. RSVP timing matches
        THINGS-EEG2: each image 100\,ms followed by a 100\,ms blank, a 200\,ms
        stimulus onset asynchrony.
  \item Orthogonal task: participants detected a ``Woody'' catch image, about
        6\,\% of presentations, and responded within 2\,s at the end of each
        sequence.
  \item Stimuli: the same 16,740 THINGS-EEG2 images and the same split, the
        200 test images held out, the 16,540 training images divided between
        sessions 1--2 and 3--4. Roughly 4--5 repetitions of each training image
        and 80 of each test image, about 83,520 trials per participant,
        1.6 million in total.
\end{itemize}

\paragraph{Zero-shot retrieval.}
Because the 200 test concepts share no object concept with the 1,654 training
concepts, no object kind in the test gallery is ever seen during training. The
200-way identification is therefore zero-shot with respect to object concept, not
merely to image, and both datasets inherit this property from the same split.

\subsection{Model architecture}
\label{sec:towers}

\begin{figure}[t]
  \centering
  \includegraphics[width=\linewidth]{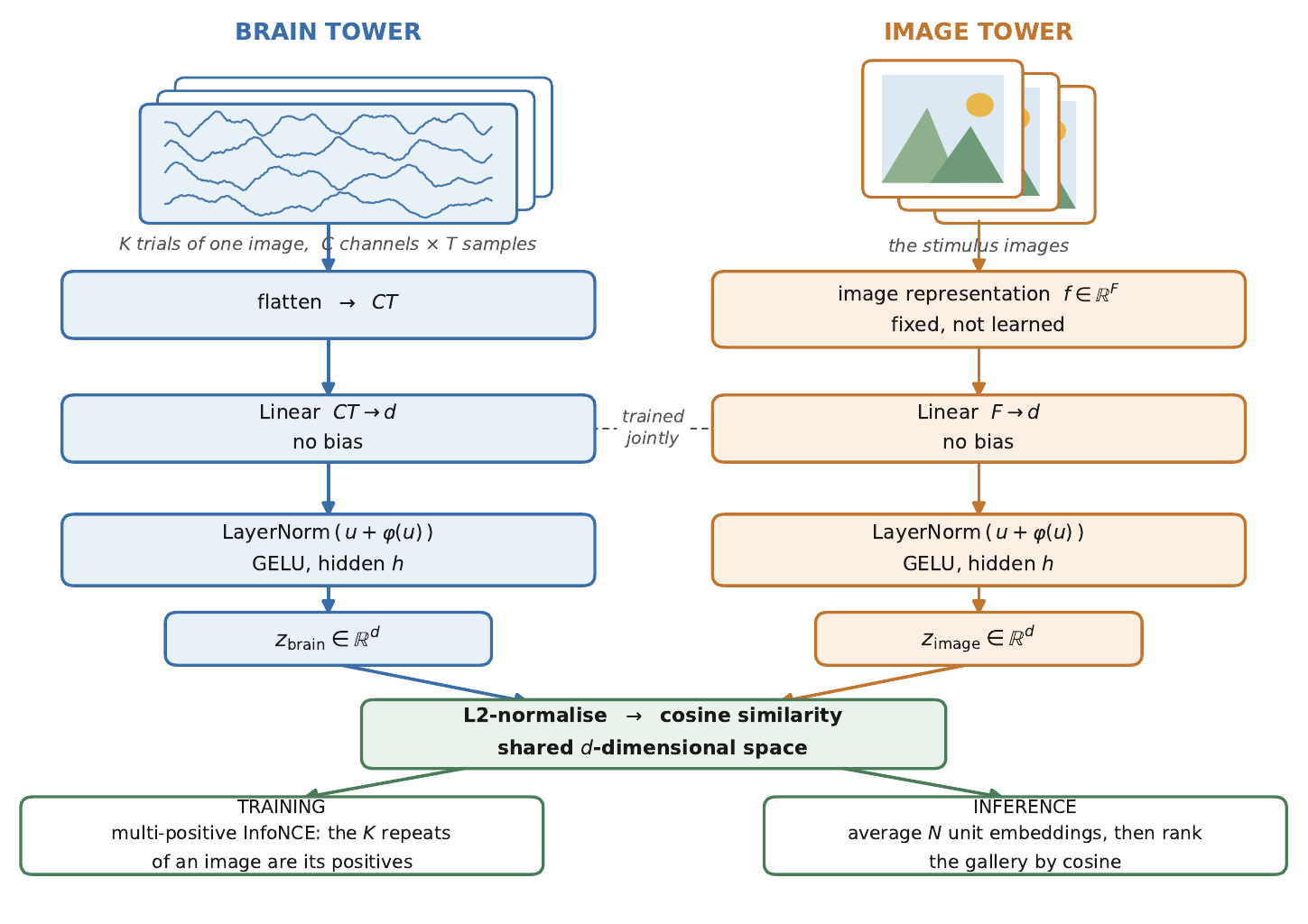}
  \caption{The two towers. An EEG trial of $C$ channels by $T$ samples is
  flattened and passed through one bias-free linear map and a residual block; the
  stimulus is described by a fixed representation $f \in \mathbb{R}^{F}$ and
  passed through a tower of the same shape. Both map into a shared
  $d$-dimensional space. The towers are trained jointly, so the image tower's
  output is a point in a learned space rather than a predicted image embedding.
  The $K$ repeats of an image are all positives for it during training; at
  inference the unit embeddings of $N$ repeats are averaged and the gallery ranked
  by cosine. The widths $d$ and $h$ are given in Section~\ref{sec:towers}, and
  $C$, $T$ and $F$ in Section~\ref{sec:descriptor}.}
  \label{fig:model}
\end{figure}

The model diagram is displayed in Figure  \ref{fig:model}. It is made of two 
towers, one for the brain signals and one for the images. 
Both towers map their input into the same embedding space of width $d = 1{,}024$
by the same two-stage recipe: one linear map without bias, then a residual block
of hidden width $h = 1{,}024$. The objective that ties the two outputs together 
is described in Section~\ref{sec:loss}.

\paragraph{The residual block.}
Each tower ends in a two-layer perceptron wrapped in a skip connection and
followed by layer normalisation, following \citet{zheng2026hve}. Using
$\varphi$ for the perceptron and $u$ for
the block's input,
\begin{align}
  \varphi(u) &= W_2\,\sigma(W_1 u + b_1) + b_2, \\
  R(u)       &= \LN\!\left(u + \varphi(u)\right),
\end{align}
with $W_1 \in \mathbb{R}^{h \times d}$, $W_2 \in \mathbb{R}^{d \times h}$,
$b_1 \in \mathbb{R}^{h}$, $b_2 \in \mathbb{R}^{d}$, and $\sigma$ the GELU
nonlinearity, $\sigma(x) = x\,\Phi(x)$ where $\Phi$ is the standard normal
cumulative distribution function. Layer normalisation acts across the $d$
components of its argument:
\begin{equation}
  \LN(v) = \gamma \odot \frac{v - \mu(v)}{\sqrt{s(v) + \epsilon}} + \beta,
\end{equation}
where $\mu(v)$ and $s(v)$ are the mean and the variance of the entries of $v$, the
gain $\gamma$ and shift $\beta \in \mathbb{R}^{d}$ are learned, $\odot$ is
elementwise multiplication, and $\epsilon = 10^{-5}$ guards the division.

\paragraph{Brain tower.}
A trial is a matrix $X \in \mathbb{R}^{C \times T}$ of $C$ channels by $T$
samples. It is flattened, projected, and passed through the block:
\begin{equation}
  \zb = R_b\!\left(W_b \vecop(X)\right), \qquad
  W_b \in \mathbb{R}^{d \times CT}, \quad \text{no bias}.
  \label{eq:brain}
\end{equation}
$\vecop(\cdot)$ stacks channels and time into a single vector of $CT$
entries, so the first layer is one dense map in which every channel--timepoint
pair has its own weight into each of the $d$ outputs.

\paragraph{Image tower.}
An image representation is obtained from each image, a vector
$f \in \mathbb{R}^{F}$. It is fixed: computed once from the image and never
learned, so the tower is the only part that is trained. Which representation, and
the alternatives we tested in its place, is the subject of
Section~\ref{sec:descriptor}; the tower does not depend on that choice beyond the
width $F$. The vector enters through a single bias-free linear map:
\begin{equation}
  \zi = R_i\!\left(V f\right), \qquad
  V \in \mathbb{R}^{d \times F}, \quad \text{no bias}.
  \label{eq:image}
\end{equation}
$R_b$ and $R_i$ have separate parameters: the towers share the embedding space,
not the weights.

\paragraph{Retrieval rule.}
At test time the $N$ available repeats of an image are combined in the embedding
space, not in the signal. Each trial is embedded and normalised, the unit
embeddings are averaged, and the 200 gallery images are ranked by cosine:
\begin{align}
  \hat z(X) &= \frac{\zb(X)}{\lVert \zb(X) \rVert},
  \qquad q = \frac{1}{N} \sum_{n} \hat z(X_n), \label{eq:avg} \\
  \hat m &= \argmax_m \left\langle \frac{q}{\lVert q \rVert},\;
            \frac{\zi(f_m)}{\lVert \zi(f_m) \rVert} \right\rangle .
            \label{eq:rank}
\end{align}
Averaging the signals first and embedding once is a different estimator, 
and it is inconsistent with the training procedure.

\subsection{The training objective}
\label{sec:loss}

We train on single trials. An image is seen several times, those repeats are not
interchangeable copies, they are separate noisy draws of the same underlying
response, and the objective has to say that all of them belong to the same
image without ever asking them to look like each other.

\paragraph{Setup.}
A batch holds $B$ images and, for each of them, every trial of that image that the
batch contains: $R$ trials in total, indexed $r = 1 \dots R$. The assignment
$o(r) \in \{1 \dots B\}$ names the image that trial $r$ belongs to, and
\begin{equation}
  P(i) = \{\, r : o(r) = i \,\}, \qquad K_i = |P(i)|, \qquad \sum_i K_i = R
\end{equation}
collects the repeats of image $i$ present in the batch. Writing $\hat z_r$ and
$\hat g_i$ for the unit-normalised tower outputs of trial $r$ and image $i$, the
batch of similarities is
\begin{equation}
  S_{ri} = e^{\lambda} \left\langle \hat z_r, \hat g_i \right\rangle,
\end{equation}
where $\lambda$ is a learned log inverse temperature, initialised at
$\log(1/0.07)$ and clamped to $[0, \log 100]$ so that $e^{\lambda} \in [1, 100]$.
The clamp prevents the collapse an unbounded scale invites early in training.
Negatives are the other images and trials of the same batch.

\paragraph{The two directions are not the same problem.}
The objective has two terms, one for each direction in which the match can be
scored. $L_{b \to i}$, the \emph{brain-to-image} loss, asks of every trial which
of the $B$ images in the batch produced it. $L_{i \to b}$, the
\emph{image-to-brain} loss, asks of every image which of the $R$ trials came from
it. Both are minimised, jointly and with equal weight, as their average in
\eqref{eq:loss}.

For a trial there is exactly one correct image, so brain to image is ordinary
softmax classification over the $B$ image columns:
\begin{equation}
  L_{b \to i} = -\frac{1}{R} \sum_{r}
    \log \frac{\exp\!\left(S_{r,o(r)}\right)}{\sum_{j} \exp\!\left(S_{rj}\right)} .
\end{equation}
For an image there are $K_i$ correct trials, not one, so image to brain cannot be
the same construction. We pool the positives inside the logarithm, which asks the
image to place probability mass on the set of its own trials rather than on any
particular one:
\begin{align}
  L_{i \to b} &= -\frac{1}{B} \sum_{i}
    \log \frac{\sum_{r \in P(i)} \exp\!\left(S_{ri}\right)}{\sum_{r} \exp\!\left(S_{ri}\right)},
    \label{eq:i2b} \\
  L &= \tfrac{1}{2}\left(L_{b \to i} + L_{i \to b}\right).
  \label{eq:loss}
\end{align}

The two terms play different roles. Equation~\eqref{eq:i2b} pools the positives
of an image inside the logarithm, so it is satisfied when the total mass on
$P(i)$ is high; a single well-placed repeat can account for much of that mass, and
the term does not by itself require every repeat to be close to the image. What
supervises each trial individually is $L_{b \to i}$, which scores every row
against the correct image column. Together they ask that each trial identify its
image, while the image is not forced to choose among its own repeats.

Methods that average the repeats before training do not face this question at all:
averaging leaves one vector per image and the standard single-positive loss
applies unchanged. The construction here is what makes training on unaveraged
trials possible, which is what the single-trial evaluation in
Section~\ref{sec:results} requires.

\subsection{Architecture details}
\label{sec:descriptor}

\paragraph{Channel selection.}
Of the channels each system records we keep $C = 17$, all posterior:

\begin{center}
\small
Pz, P1, P2, P3, P4, P5, P6, P7, P8,\quad
POz, PO3, PO4, PO7, PO8,\quad
Oz, O1, O2
\end{center}

\noindent
The evoked response to a visual object arises in occipital and ventral visual
cortex, and these are the electrodes that sit over it; the rest of the montage is
further from the generators of the response we are trying to decode.

\paragraph{Trial length.}
Both datasets are analysed at 250\,Hz: THINGS-EEG2 is resampled from its
acquisition rate of 1000\,Hz, and Alljoined-1.6M was resampled from 256\,Hz. 
Each trial spans 0 to 1\,s after stimulus onset, so $T = 250$
samples, and the brain tower receives $CT = 17 \times 250 = 4{,}250$ numbers per
trial.

\paragraph{Image representation.}
The representation used throughout is a concatenation of three blocks, $F = 1{,}096$
dimensions in total.

\begin{table}[h]
  \centering
  \small
  \begin{tabular}{@{}l p{0.70\linewidth} r@{}}
    \toprule
    Block & What it measures & dims \\
    \midrule
    V1   & Steerable pyramid, 4 scales $\times$ 6 orientations, complex-cell
           energy $|c|^2$ followed by divisive normalisation
           \cite{carandini2012normalization}; pooled on a $3 \times 3$ grid (216)
           and over the whole image (24)                                   & 240 \\[2pt]
    PS   & First 64 principal components of the 1,126 Portilla--Simoncelli
           texture statistics \cite{portilla2000parametric}: correlations among
           V1 outputs across orientation, scale and position
                                                                            & 64 \\[2pt]
    Standard & 88 statistics on each of the 9 patches: luminance level and histogram,
           colour, coarse layout, scene statistics, and GLCM texture        & 792 \\
    \midrule
    \multicolumn{2}{@{}l}{Total}                                        & 1,096 \\
    \bottomrule
  \end{tabular}
\end{table}

Most of the representation is spatial rather than global: 216 of the V1 dimensions
and all 792 Standard dimensions are computed per patch, 1,008 in all, against 88
computed on the whole image. Patches are taken row-major from a
$224 \times 224$ crop; the V1 and PS blocks see the image at $256 \times 256$.

\paragraph{PS block is reduced to 64 components.}
The Portilla--Simoncelli statistics are 1,126 numbers. Used at full width they
would make $F = 2{,}158$, and because $V$ is $d \times F$ the image tower's first
map would grow from 1,122,304 to 2,209,792 parameters, roughly doubling it, so
that a single block of the representation would account for more parameters than
everything else in that tower combined.

The projection is a decomposition learned from the training images only. The basis
is fitted on the training split, stored, and test images are projected through 
that stored basis.

\paragraph{Parameter count.}
With these values the brain tower has 6,453,248 parameters, 4,352,000 of them in
$W_b$ and 2,101,248 in its residual block, and the image tower 3,223,552,
1,122,304 and 2,101,248. With the learned temperature of Section~\ref{sec:loss}
the model has 9,676,801 parameters in total. Both residual blocks are the same
size because $d$ and $h$ are shared; the towers differ only in the width of their
input.

\section{Results}
\label{sec:results}

We evaluate the proposed method on a 200-way zero-shot identification task. 
Given EEG recorded while a participant viewed one of the 200 test images, 
the model ranks all 200 candidates and we report the rank of the correct one. 
None of the 200 test concepts appears in training (Section~\ref{sec:datasets}), 
so no test object kind has been seen before. Chance is 0.5\,\% Top-1. 
Results are reported as a function of $N$, the number of test repeats 
averaged per image under the rule of Equations~\eqref{eq:avg}--\eqref{eq:rank}, 
and averaged over subjects. Each model is trained once. When $N$ is below the
number of repeats an image provides, the value reported is the mean over ten
prespecified draws of which repeats are averaged, so that it does not depend on
one choice of subset; when $N$ reaches that number there is a single such set.

\begin{figure}[t]
  \centering
  \includegraphics[width=\linewidth]{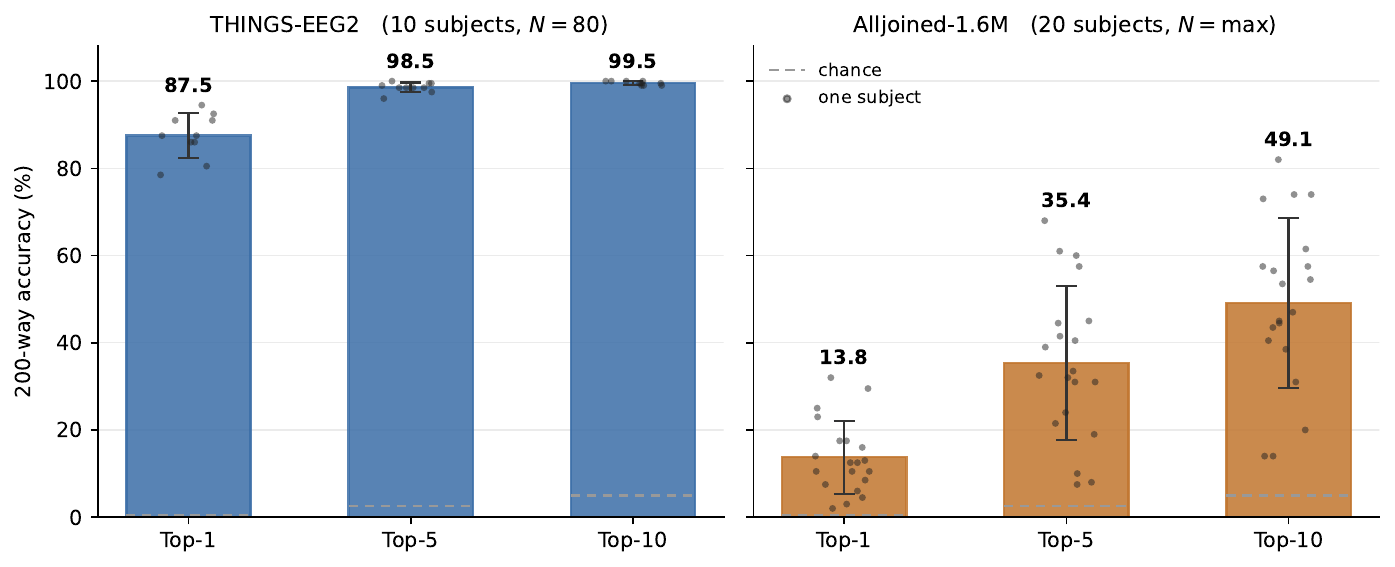}
  \caption{200-way retrieval at the largest number of averaged repeats each
  dataset admits. Bars give the mean across subjects, error bars one standard
  deviation across subjects, and each dot is one subject. Dashed lines mark
  chance, $k/200$. Alljoined-1.6M provides 77 to 84 test repeats per image, so no
  fixed $N$ uses all of them and the column averages every repeat each image has,
  81.1 on average. The pipeline and every constant are identical across the two
  panels, but the datasets differ in participants and recording setup as well as
  in amplifier, so the gap between them cannot be attributed to hardware alone.}
  \label{fig:topk}
\end{figure}

\begin{figure}[t]
  \centering
  \includegraphics[width=0.78\linewidth]{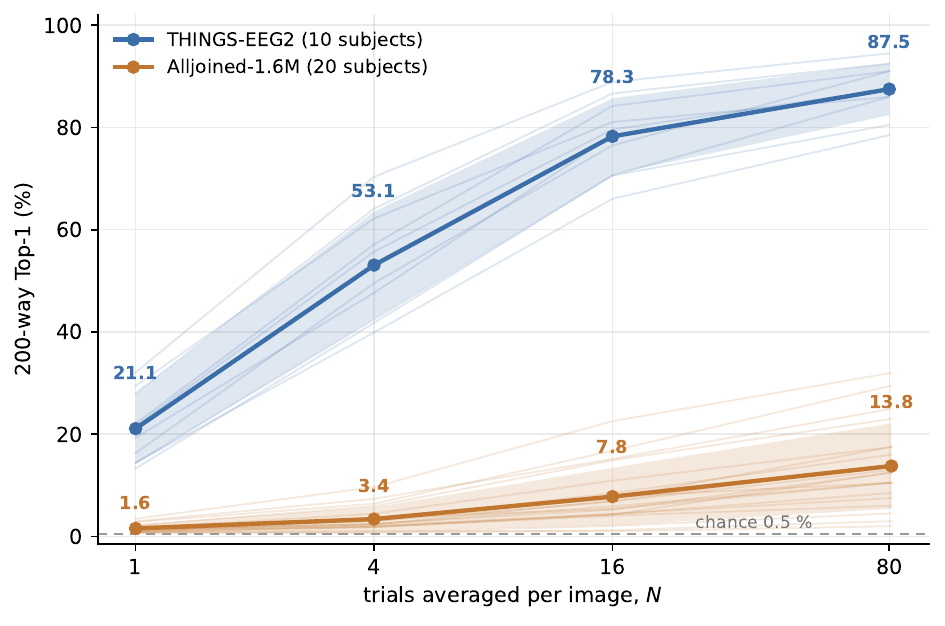}
  \caption{Top-1 accuracy as a function of the number of trials averaged per
  image. Heavy lines give the mean across subjects, shaded bands one standard
  deviation, and faint lines individual subjects. The abscissa is logarithmic; the
  final Alljoined point is placed at its mean repeat count. Neither curve has
  saturated at the largest $N$ available.}
  \label{fig:vsn}
\end{figure}

\subsection{Retrieval accuracy}

Figure~\ref{fig:topk} shows accuracy at the largest $N$ each dataset admits. On
THINGS-EEG2 the model identifies the correct image in $87.5 \pm 5.1$\,\% of cases
at $N = 80$, with $98.5 \pm 1.1$\,\% Top-5 and $99.5 \pm 0.4$\,\% Top-10. From a
single trial it reaches $21.1$\,\% Top-1, forty-two times chance. On
Alljoined-1.6M, recorded with a consumer amplifier with a higher noise floor, the same pipeline 
and the same constants give $13.8 \pm 8.4$\,\% Top-1, $35.4 \pm 17.6$\,\% Top-5 and 
$49.1 \pm 19.5$\,\% Top-10.

Accuracy grows monotonically with $N$ on both datasets and has not saturated at
the largest $N$ available (Figure~\ref{fig:vsn}).

\begin{figure}[t]
  \centering
  \includegraphics[width=0.82\linewidth]{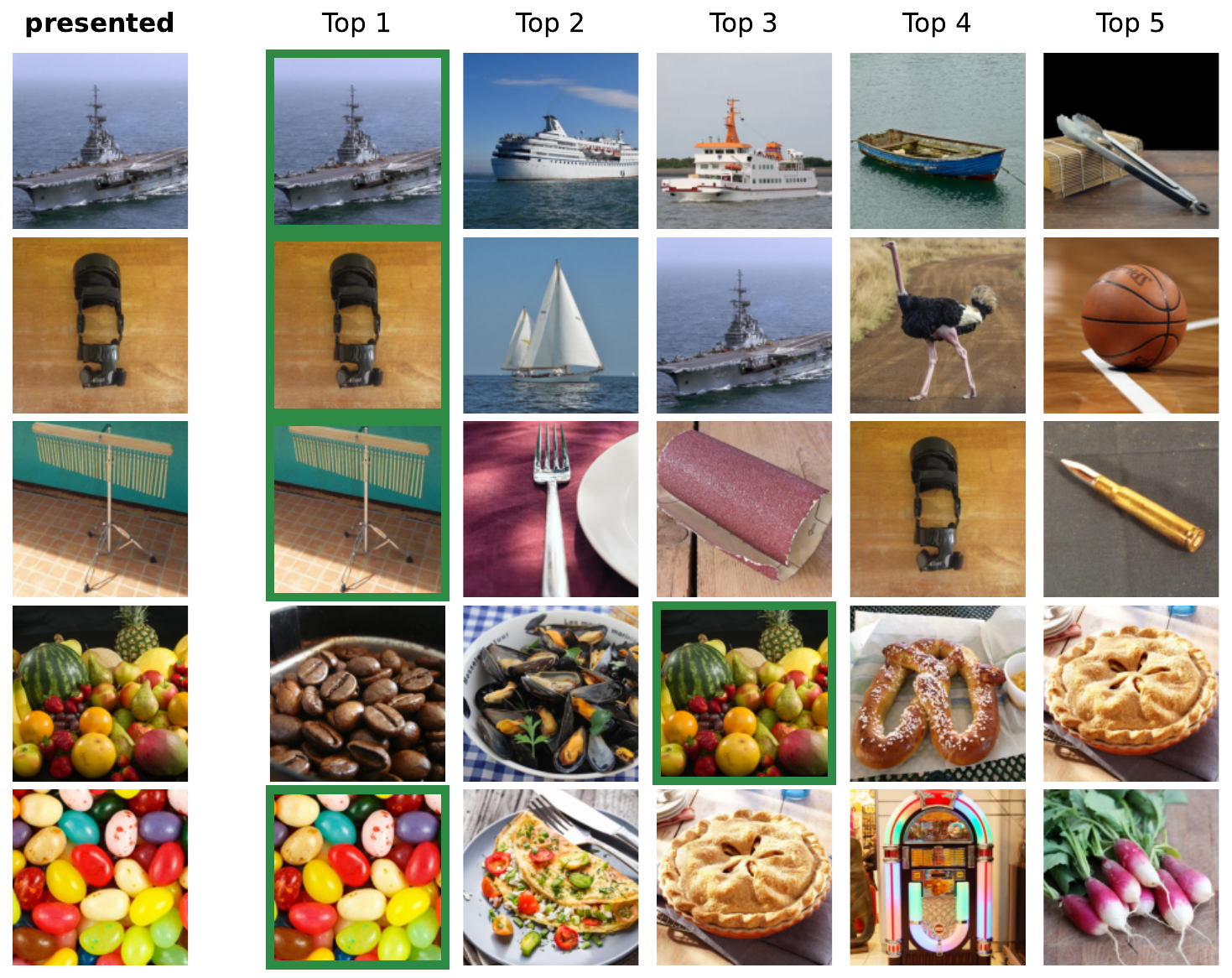}
  \caption{Retrieval for five test images, subject 1 of THINGS-EEG2. The left
  column is the image the participant viewed; the remaining columns are the five
  gallery images ranked highest from their EEG, best first. The correct image is
  outlined in green. Four of the five are correct at rank 1, consistent with this
  subject's 87.5\,\% Top-1 and 99.5\,\% Top-5. The incorrect candidates share
  luminance, colour, texture and coarse layout with the presented image rather
  than its meaning.}
  \label{fig:examples}
\end{figure}

Figure~\ref{fig:examples} shows what the retrieval looks like for individual
images. The candidates ranked above or alongside the correct one are not semantic
neighbours. A bowl of fruit is displaced by a heap of coffee beans and a dish of
mussels, both matches of colour distribution and texture across unrelated
categories; a chime retrieves a fork, sandpaper and a bullet, objects that share
its elongated bright form and nothing else. The errors are confusions of
appearance rather than of category, which is the qualitative counterpart of the
comparison in Section~\ref{sec:ablation}.

The two datasets differ in the dispersion across participants as well as in the
mean. On THINGS-EEG2 the ten subjects form a narrow bundle, from 78.5 to 94.5\,\%
Top-1 at $N = 80$. On Alljoined the twenty subjects fan out from 32.0 to 2.0\,\%,
and the three weakest remain close to chance even with every available repeat
averaged. Accuracy on Alljoined-1.6M is therefore both lower and far less
predictable from participant to participant. The two datasets differ in
participants, laboratory and acquisition setup as well as in amplifier, so this
contrast describes the two corpora rather than isolating the effect of hardware.

\subsection{The image representation determines performance}
\label{sec:ablation}

Because the image tower depends on the representation $f$ only through its width
(Section~\ref{sec:towers}), representations can be compared under identical
conditions: the same EEG, split, normalisation, objective, stopping rule and
evaluation, with only $f$ exchanged. Table~\ref{tab:representations} reports ten
such comparisons on both datasets.

\begin{table}[t]
  \centering
  \small
  \begin{tabular}{@{}l r r r@{}}
    \toprule
    & & \multicolumn{2}{c}{200-way Top-1 \%} \\
    \cmidrule(l){3-4}
    Image representation & dims & THINGS-EEG2 & Alljoined-1.6M \\
    & & $N=80$ & $N=\max$ \\
    \midrule
    \textbf{This work: V1 + PS + Standard} & \textbf{1,096} & \textbf{87.5} & \textbf{13.8} \\
    Standard only & 792 & 82.0 & 11.2 \\
    V1 only & 240 & 34.0 & 6.0 \\
    PS only (64 PCs) & 64 & 24.6 & 3.7 \\
    Faithful V1+V2 model & 1,406 & 62.6 & 9.2 \\
    ResNet50 layer1 & 256 & 53.9 & 8.0 \\
    ResNet50 layer2 & 512 & 64.2 & 10.7 \\
    ResNet50 layer3 & 1,024 & 74.0 & 12.8 \\
    ResNet50 layer4 & 2,048 & 28.2 & 6.8 \\
    CLIP ViT-bigG/14 & 1,280 & 35.2 & 6.8 \\
    \midrule
    \multicolumn{4}{@{}l}{\emph{Published, per-subject models on the same test sets}} \\
    Fused intermediate layers \citep{wang2026nvol} (three intermediate CLIP layers) & --- & 78.1 & --- \\
    Visual feature fusion \citep{zheng2026hve} (CLIP RN50 + ViT-B/32 + SDXL VAE) & --- & 75.7 & --- \\
    ATM-S \citep{li2024atms} (CLIP) & --- & 30.2 & 0.5 \\
    ENIGMA \citep{kneeland2026enigma} (CLIP ViT-H/14) & --- & 27.6 & 6.0 \\
    \bottomrule
  \end{tabular}
  \caption{200-way Top-1 accuracy for ten image representations. Every row uses
  the same pipeline on the same EEG, with only the representation entering the
  image tower changed, averaged over subjects (10 for THINGS-EEG2, 20 for
  Alljoined-1.6M). Chance is 0.5\,\%. The lower block reports published
  results for per-subject models evaluated on the same test sets with the same 80
  repeats averaged, each annotated with the image embedding it aligns to; those
  figures come from their authors' own pipelines and were not measured here.
  \citet{wang2026nvol} additionally report 86.4\,\% after CSLS re-scoring of the
  similarity matrix, a test-time correction applied in none of the other rows.
  ATM-S does not exceed chance on Alljoined-1.6M: its reported 0.5, 2.0 and
  5.0\,\% Top-1, Top-5 and Top-10 are at or below the chance values of 0.5, 2.5
  and 5.0\,\%.}
  \label{tab:representations}
\end{table}

The proposed representation is the most accurate on both datasets.
Its three blocks are complementary rather than redundant: the Standard
block alone reaches $82.0$\,\%, while the V1 and PS blocks alone reach $34.0$ and
$24.6$\,\%, so the $5.5$-point gain from adding them to the Standard block is not
obtainable from either in isolation. A representation built to follow the
physiology more faithfully, using V1 energy, the full Portilla--Simoncelli
statistics and cone-opponent colour, reaches $62.6$\,\%, an interesting result in itself. 

\paragraph{Convolutional features.}
Each stage of an ImageNet-trained ResNet50 \citep{he2016resnet}, spatially
mean-pooled, was used in place of $f$. Accuracy rises with depth to the third stage and then falls sharply:
$53.9$, $64.2$, $74.0$ and $28.2$\,\% for layers 1 to 4. CLIP ViT-bigG/14, trained
to align images with language, reaches $35.2$\,\%, below every convolutional stage
except the last. Representations optimised for semantic content are thus
systematically worse predictors of the EEG response than generic mid-level features, 
and the deepest and most semantic stage of the network is the weakest of the four.

This ordering is consistent with the proposed representation. The pooled
convolutional stages describe the image by how much of each feature type it
contains, without reference to where: they are global summaries of mid-level
structure. The Standard block measures luminance, colour, coarse layout, scene
statistics and texture, which is the same level of description, and the V1 and PS
blocks add oriented energy and its higher-order correlations. That both routes to
mid-level description outperform both semantic embeddings and a faithful cortical
model indicates that mid-level appearance is the more effective retrieval target
under this pipeline. It does not establish that these recordings carry no
semantic information, only that a representation built around semantics is the
weaker target here.

The proposed representation computes its statistics on a $3 \times 3$ grid rather
than over the whole image, and exceeds the best pooled convolutional stage by
$13.5$ points. The two differ in more than spatial pooling: in the statistics
themselves and in how they were obtained. This comparison therefore does not
isolate spatial resolution as the cause of the gain.

\paragraph{Agreement across datasets.}
The ordering of the ten representations is strongly correlated across the two
datasets (Spearman $\rho = 0.95$, $p < 10^{-4}$, computed on the unrounded
accuracies), on disjoint participants and different equipment. The same
representations are therefore the more effective targets in both corpora. Two
groups change order.
The Standard block and the third ResNet50 stage exchange second and third place,
and CLIP, the V1 block and the fourth ResNet50 stage reorder among themselves;
these last three span $0.8$ points on Alljoined.

\paragraph{Published methods.}
The lower block of Table~\ref{tab:representations} places these results against
methods evaluated on the same test sets with the same 80 repeats averaged, each
aligning EEG to a semantic embedding. The present model reaches $87.5$\,\% on
THINGS-EEG2 and $13.8$\,\% on Alljoined-1.6M, above every published figure on
both. The two strongest published results are
the ones that depart from a final semantic embedding: \citet{wang2026nvol} fuse
three intermediate CLIP layers and reach $78.1$\,\%, where their best single
layer, chosen per participant, gives $73.6$\,\%. \citet{zheng2026hve} fuse two CLIP encoders with a variational autoencoder latent,
which carries appearance rather than semantics, and reach $75.7$\,\%. The methods
aligning to a final CLIP embedding alone reach $30.2$ and $27.6$\,\% on
THINGS-EEG2, and on Alljoined-1.6M ATM-S does not exceed chance at all. The ordering
within the published literature therefore follows the same pattern as the
controlled comparison above.

\section{Conclusion}

Two choices account for the results reported here. The first is the objective. 
A set of repeated trials of one image is not a set of
distinct examples to be told apart; it is several noisy observations of a single
response. Averaging them away before training, as is common, removes the question
but also removes the single-trial regime we set out to measure. Taking
them instead as simultaneous positives of one image, and training on single trials
rather than on their average, matches the loss to the way the data were collected
and preserves the single-trial regime in which the model must eventually operate.

The second is the target. Under a pipeline in which nothing but the image
representation varies, mid-level visual statistics outperform semantic embeddings
on both datasets, by margins far larger than the spread across subjects.
The same ordering appears inside a single pretrained network, where successive
stages of a ResNet50 improve up to the third and then collapse at the fourth and
most semantic one, and it is preserved across two corpora recorded with different
equipment, in different laboratories, from different participants. Under this pipeline the more effective
target is appearance rather than semantics: oriented energy, texture, colour and
coarse layout. We take this as evidence about which targets are useful for
retrieval from these recordings, not as evidence that the recordings lack
semantic content.

This conclusion is specific to retrieval, and it raises the question it does not
answer. Identifying an image among candidates requires only a signature that
separates it from the alternatives, and mid-level statistics supply one.
Reconstruction requires a representation a generator can be conditioned on, and
the appearance statistics that make retrieval work are not obviously sufficient
for that: a generator driven by them would have the right texture, colour and
layout without any guarantee about the object depicted. Whether the best target
for reconstruction is the same as the best target for retrieval, some combination
of the two, or a representation that separates appearance from identity, remains open.
\bibliographystyle{plainnat}
\bibliography{refs}

\clearpage
\appendix
\begin{center}
  {\LARGE\bfseries Appendix}
\end{center}
\vspace{1.5em}

\section{Per-subject results}
\label{app:subjects}

Tables~\ref{tab:subjects_things} and \ref{tab:subjects_alljoined} give the
retrieval accuracy of every participant. The dispersion across participants is
markedly larger on Alljoined-1.6M than on THINGS-EEG2.

\begin{table}[H]
  \centering
  \small
  \begin{tabular}{@{}lrrrr@{\hspace{1.1em}}rr@{}}
    \toprule
    & \multicolumn{4}{c}{Top-1 \%} & \multicolumn{2}{c}{at $N{=}80$} \\
    \cmidrule(lr){2-5} \cmidrule(lr){6-7}
    Subject & $N{=}1$ & $N{=}4$ & $N{=}16$ & $N{=}80$ & Top-5 & Top-10 \\
    \midrule
    S01 & 19.3 & 47.6 & 78.4 & 87.5 & 99.5 & 100.0 \\
    S02 & 16.3 & 49.5 & 76.5 & 91.0 & 99.0 & 100.0 \\
    S03 & 21.6 & 55.7 & 79.6 & 87.5 & 99.5 & 100.0 \\
    S04 & 14.4 & 39.9 & 66.0 & 78.5 & 96.0 & 99.0 \\
    S05 & 14.3 & 42.4 & 70.6 & 80.5 & 98.5 & 99.5 \\
    S06 & 22.1 & 57.1 & 84.2 & 91.0 & 100.0 & 100.0 \\
    S07 & 29.4 & 62.2 & 81.0 & 86.0 & 97.5 & 99.0 \\
    S08 & 32.1 & 70.3 & 88.9 & 94.5 & 98.5 & 99.5 \\
    S09 & 13.3 & 41.8 & 70.7 & 86.0 & 98.5 & 99.0 \\
    S10 & 28.0 & 64.1 & 86.6 & 92.5 & 98.5 & 99.5 \\
    \midrule
    Mean & 21.1 & 53.1 & 78.3 & 87.5 & 98.5 & 99.5 \\
    SD & 6.8 & 10.5 & 7.4 & 5.1 & 1.1 & 0.4 \\
    \bottomrule
  \end{tabular}
  \caption{Per-subject 200-way retrieval on THINGS-EEG2. Chance is 0.5\,\% Top-1,
  2.5\,\% Top-5 and 5.0\,\% Top-10.}
  \label{tab:subjects_things}
\end{table}

\begin{table}[H]
  \centering
  \small
  \begin{tabular}{@{}lrrrr@{\hspace{1.1em}}rr@{}}
    \toprule
    & \multicolumn{4}{c}{Top-1 \%} & \multicolumn{2}{c}{at $N{=}\max$} \\
    \cmidrule(lr){2-5} \cmidrule(lr){6-7}
    Subject & $N{=}1$ & $N{=}4$ & $N{=}16$ & $N{=}\max$ & Top-5 & Top-10 \\
    \midrule
    S01 & 0.9 & 3.5 & 5.4 & 10.5 & 32.5 & 47.0 \\
    S02 & 3.4 & 9.7 & 22.5 & 32.0 & 68.0 & 82.0 \\
    S03 & 2.2 & 5.9 & 14.9 & 23.0 & 60.0 & 74.0 \\
    S04 & 1.2 & 2.4 & 5.9 & 10.5 & 31.0 & 44.5 \\
    S05 & 1.8 & 3.0 & 8.5 & 16.0 & 33.5 & 53.5 \\
    S06 & 2.8 & 6.4 & 16.8 & 29.5 & 61.0 & 74.0 \\
    S07 & 1.1 & 1.8 & 4.2 & 12.5 & 31.0 & 43.5 \\
    S08 & 0.9 & 1.8 & 4.0 & 6.0 & 19.0 & 31.0 \\
    S09 & 0.7 & 0.7 & 1.2 & 3.0 & 7.5 & 14.0 \\
    S10 & 1.9 & 3.6 & 7.7 & 10.5 & 40.5 & 57.5 \\
    S11 & 0.8 & 0.9 & 2.1 & 4.5 & 10.0 & 20.0 \\
    S12 & 1.5 & 2.3 & 7.0 & 14.0 & 41.5 & 56.5 \\
    S13 & 1.5 & 3.0 & 6.8 & 13.0 & 39.0 & 54.5 \\
    S14 & 3.0 & 7.3 & 15.2 & 25.0 & 57.5 & 73.0 \\
    S15 & 1.4 & 2.5 & 5.3 & 12.5 & 32.0 & 45.0 \\
    S16 & 1.3 & 2.1 & 4.4 & 7.5 & 21.5 & 40.5 \\
    S17 & 0.9 & 1.9 & 4.3 & 8.5 & 24.0 & 38.5 \\
    S18 & 1.6 & 4.5 & 10.9 & 17.5 & 45.0 & 61.5 \\
    S19 & 0.8 & 1.0 & 1.0 & 2.0 & 8.0 & 14.0 \\
    S20 & 1.6 & 3.3 & 7.5 & 17.5 & 44.5 & 57.5 \\
    \midrule
    Mean & 1.6 & 3.4 & 7.8 & 13.8 & 35.4 & 49.1 \\
    SD & 0.8 & 2.3 & 5.6 & 8.4 & 17.6 & 19.5 \\
    \bottomrule
  \end{tabular}
  \caption{Per-subject 200-way retrieval on Alljoined-1.6M. Chance is 0.5\,\% Top-1,
  2.5\,\% Top-5 and 5.0\,\% Top-10.}
  \label{tab:subjects_alljoined}
\end{table}

\section{The image representation}
\label{app:features}

The representation is the concatenation of three blocks, $F = 1{,}096$ dimensions
(Section~\ref{sec:descriptor}).

\paragraph{V1, 240 dimensions.}
A steerable pyramid with 4 scales and 6 orientations is applied to the luminance
channel of the image at $256 \times 256$. Complex-cell energy $|c|^2$ is followed
by divisive normalisation, each unit divided by the energy pooled across
orientations at its own scale and location \citep{carandini2012normalization}.
The result is pooled on a $3 \times 3$ grid ($4 \times 6 \times 9 = 216$) and over
the whole image ($4 \times 6 = 24$).

\paragraph{PS, 64 dimensions.}
The 1,126 Portilla--Simoncelli texture statistics
\citep{portilla2000parametric}, which \citet{freeman2011metamers} use as a model
of mid-ventral processing, are computed on the same $256 \times 256$ luminance
image and reduced to their first 64 principal components. The basis is fitted on the training images only and stored, and test
images are projected through the stored basis.

\paragraph{Standard, 792 dimensions.}
88 statistics are computed on each of the 9 patches of a $3 \times 3$ grid taken
row-major from a $224 \times 224$ crop. The 88 are:

\begin{itemize}\setlength{\itemsep}{2pt}
  \item \textbf{Luminance (12).} Mean, RMS contrast, skewness, kurtosis, and an
        8-bin luminance histogram.
  \item \textbf{Colour (24).} CIELAB $a$ and $b$ mean and standard deviation,
        mean chroma, mean and standard deviation of saturation, colourfulness, an
        8-bin hue histogram, and the fraction of pixels falling in each of eight
        colour categories (black, white, grey, red, yellow, green, blue,
        magenta).
  \item \textbf{Texture, GLCM (8).} Contrast, homogeneity, energy and correlation
        of the grey-level co-occurrence matrix, at two offsets.
  \item \textbf{Layout (24).} Mean luminance on a $4 \times 4$ sub-grid of the
        patch (16), and mean CIELAB $a$ and $b$ on a $2 \times 2$ sub-grid (8).
  \item \textbf{Scene and object statistics (20).} Foreground fraction,
        centre-to-border luminance and colour ratios, background uniformity,
        blur measured by the variance of the Laplacian, the centre-to-border blur
        ratio, clutter as the log number of connected components, left--right and
        top--bottom symmetry, luminance entropy, fractal dimension, the fraction
        of near-white and of saturated pixels, centre-weighted contrast, the
        centroid and spread of the edge map in $x$ and $y$, the ratio of global
        to local contrast, and an object-size proxy.
\end{itemize}

\noindent
Two further families were computed and deliberately excluded: spatial-frequency
and gradient statistics, which the V1 block already measures and which were worse
when included.

\section{Hyperparameters}
\label{app:hyper}

All values are identical for both datasets and for every representation in
Table~\ref{tab:representations}; none was tuned per dataset or per arm.

\begin{table}[H]
  \centering
  \small
  \begin{tabular}{@{}l l@{}}
    \toprule
    Embedding width $d$ & 1,024 \\
    Residual hidden width $h$ & 1,024 \\
    Nonlinearity & GELU \\
    Temperature at initialisation $1/e^{\lambda}$ & 0.07 \\
    Temperature clamp & $e^{\lambda} \in [1, 100]$ \\
    \midrule
    Optimiser & AdamW \\
    Learning rate & $5 \times 10^{-4}$ \\
    Weight decay & $10^{-2}$ \\
    Schedule & linear warmup then cosine decay \\
    Warmup & 10 steps \\
    Batch & 1,024 images, with all repeats of each \\
    Maximum epochs & 100 \\
    Early stopping & validation 2-way, patience 15 \\
    \midrule
    Validation split & 10\,\% of the 1,654 training concepts, held out whole \\
    Test repeat draws & 10 per $N$ below the available repeat count \\
    \bottomrule
  \end{tabular}
  \caption{Training and evaluation hyperparameters.}
  \label{tab:hyper}
\end{table}

\end{document}